# Evaluating the Potential of Small Language Models to Support Mathematics Education

Eleni A. Dimitriadou [0000-0001-9257-0999] Michail N. Giannakos [0000-0002-8016-6208]
Learner-Computer Interaction lab
Faculty of Information Technology and Electrical Engineering
Department of Computer Science
Norwegian University of Science and Technology, Trondheim, Norway.
eleni.a.dimitriadou@ntnu.no , michailg@ntnu.no

## Abstract

Small Language Models (SLMs) offer opportunities for resource-efficient AI applications in education, yet their capacity to support pedagogically meaningful tasks remains underexplored. Grounded in formative feedback and conceptual change theories, this study evaluates three SLMs in mathematical problem solving and explaining students’ misconceptions. Using parameter-efficient fine-tuning, we assessed model performance on 1,319 mathematical problems and conducted a blinded evaluation in which 30 mathematics educators assessed explanations of 29 incorrect-answer cases. Results showed that SLMs achieved up to 92.19% accuracy in mathematical problem solving. However, performance in explaining misconceptions differed substantially, with Llama achieving the highest educator acceptance despite lower problem-solving accuracy. All three models performed significantly below the reference misconception explanations. These findings highlight that mathematical problem-solving accuracy does not necessarily translate into the ability to provide diagnostically appropriate explanations. The study contributes empirical evidence on the potential and limitations of SLMs for mathematics education, suggesting that resource-efficient models could support teachers in interpreting students’ misconceptions, provided their outputs are subject to educator verification and pedagogically informed integration.

## Introduction

Large language models (LLMs) have demonstrated considerable potential in education, supporting applications such as intelligent tutoring, question answering, automated assessment, and educational content generation (Al Faraby et al. 2024; Al-Abri 2025; Liu et al. 2025a; Wang et al. 2025b; Zimotti 2026). Recent advances have also demonstrated their capacity to perform domain-specific educational tasks, including assessing students’ written responses and solving mathematical problems (Latif and Zhai 2024; Zhang et al. 2025a). However, the substantial computational and infrastructural requirements of many LLMs present challenges for their widespread adoption, particularly in educational environments with limited technical and financial resources. Deploying such models may require dedicated computing infrastructure, ongoing operational costs, and reliance on external services, raising concerns about accessibility, scalability, and student data privacy (Wang et al. 2025a; Van Nguyen et al. 2025; Fawzi et al. 2024). These challenges highlight the need to explore more resource-efficient AI solutions that can support educational practices without requiring extensive computational infrastructure.

Small Language Models (SLMs) have emerged as a promising alternative, offering useful language generation and reasoning capabilities with substantially fewer parameters and lower computational requirements (Wei et al. 2025a; Marco et al. 2025). Unlike larger general-purpose models, SLMs can be adapted to specific tasks through techniques such as parameter-efficient fine-tuning, potentially enabling their deployment on local or resource-constrained devices (Van Nguyen et al. 2025; UNESCO 2024). Recent research has demonstrated that appropriately trained SLMs can achieve promising performance in mathematical reasoning and other domain-specific tasks (Mitra et al. 2024; Guan et al. 2025; via Ensembles 2025). These capabilities are particularly relevant for education, where local deployment may improve accessibility, reduce dependence on external services, and provide institutions with greater control over student data. Nevertheless, computational efficiency alone does not establish educational usefulness. An important question is whether SLMs can reliably support tasks that require not only generating correct answers but also interpreting students’ difficulties and providing pedagogically meaningful explanations.

Because of their efficiency and scalability, SLMs can potentially operate on local devices without requiring continuous Internet connectivity (UNESCO 2024). This capability is particularly relevant for promoting equitable access to AI-powered educational tools in resource-constrained environments (Wei et al. 2025a). Previous studies suggest that further training or fine-tuning SLMs in educational contexts can yield promising results across several domains (Bulathwela et al. 2024), including mathematics education (via Ensembles 2025). Nevertheless, empirical evidence on their effectiveness in pedagogically meaningful tasks remains limited. Recent research has demonstrated that LLMs can effectively solve mathematical problems and perform reasoning tasks (Guan et al. 2025). However, relatively few studies have explored whether smaller models can provide sufficiently effective support in mathematics education, particularly under realistic deployment constraints. If effective, SLMs could support both teachers and students by providing step-by-step explanations, personalized guidance, and assistance with problem solving (Li et al. 2022; Yu et al. 2025). For instance, recent work on models such as OrcaMath suggests that SLMs can achieve strong performance on mathematical tasks (Mitra et al. 2024). Nevertheless, comprehensive and comparative studies investigating the role of SLMs in mathematics education remain limited.

From a learning sciences perspective, understanding and addressing students’ misconceptions is central to effective mathematics education. Rooted in conceptual change theory (Vosniadou 2020), misconceptions are typically defined as intuitive but incorrect mental models that must be revised to achieve a scientifically accurate understanding. In mathematics, such misconceptions often arise from the misapplication of concepts or procedures (Ozdemir and Toker¨ 2025). Addressing these misconceptions requires timely, targeted feedback, which is closely linked to improved learning outcomes (Foster 2018). However, providing high-quality feedback at scale remains a persistent challenge in educational settings.

In this context, SLMs may function as scalable formative feedback mechanisms, supporting both procedural problem-solving and the diagnosis and explanation of misconceptions. However, their reliability and pedagogical adequacy—particularly in comparison to human experts—remain underexplored. To address this gap, this study investigates whether SLMs can effectively support two key educational tasks in mathematics education: *(1) generating solutions to mathematical questions* and *(2) identifying and explaining students’ misconceptions*. Accordingly, the study is guided by the following research questions (RQs):

- **RQ1: How accurately can SLMs generate answers to students’ mathematics questions?**
- **RQ2: To what extent can SLMs generate diagnostically appropriate explanations of mathematical misconceptions, as evaluated by mathematics educators?**

To answer these questions, we conceptualize SLMs as resource-efficient tools for delivering formative feedback and evaluate three widely used models—*Llama 3.2 3B Instruct*, *Phi-4 Mini Instruct*, and *Qwen 2.5 7B Instruct*. The models are fine-tuned using parameter-efficient techniques and evaluated on two mathematics-focused datasets: *GSM8K* for problem solving and *EEDI Mining Misconceptions in Mathematics* for misconception explanation. Model performance is assessed through a combination of automated evaluation and human judgment, including a blind evaluation conducted by mathematics educators.

This study makes three contributions to learning technology research. First, it provides empirical evidence on the capabilities and limitations of resource-efficient language models across two distinct mathematics-related tasks. Second, it demonstrates the importance of evaluating mathematical problem-solving accuracy separately from the diagnostic appropriateness of misconception explanations, highlighting the limitations of relying exclusively on conventional performance benchmarks when assessing educational AI. Third, it provides implications for the development of teacher-facing AI tools that can support the interpretation of students’ mathematical errors while maintaining educators’ responsibility for verifying and contextualizing AI-generated explanations. Together, these contributions advance our understanding of the potential and limitations of SLMs for supporting mathematics education and inform the pedagogically responsible integration of resource-efficient AI technologies.

# Related Works

## *Mathematical problem solving*

Problem-solving is particularly important in the field of mathematics, and is also considered one of the most important 21st-century skills that a student should possess (Khalid et al. 2020). The main objective of teaching and learning mathematics is to develop the ability to solve complex problems, interpret diagrams, prove theorems, etc. (Wilson et al. 1993). Teaching mathematics through problem-solving means that students solve problems in order to learn mathematics, and not just to apply the mathematics they have learned. The importance of problem-solving in mathematics stems from the belief that mathematics is primarily about reasoning rather than memorization (Szabo et al. 2020). Indeed, the National Council of Teachers of Mathematics defines problem-solving in mathematics education as ”*engaging in a task for which the solution method is not known in advance*” (2000, p. 52). That is, when solving problems, students use their knowledge to find a solution to a problem, which leads to new discovery and mathematical understanding while at the same time they develop their way of thinking (Khalid et al. 2020).

Various problem-solving models have been developed so far to help students. For example, Sternberg’s seven-step approach which includes problem identification, definition, strategy formulation, information organisation, resource allocation, monitoring and evaluation (Sternberg et al. 2009). However, the generality of this model may affect its effectiveness in specific areas that require targeted approaches (Zhou et al. 2025). In addition, a more specialised model is offered by PISA 2022, which divides the problem-solving process into three stages: *formulation*, *application* and *interpretation*. This model provides a structured approach tailored to mathematics, thus offering clearer criteria for assessing students’ performance (Pisa 2022). However, despite the usefulness of the above models, students still face significant difficulties in solving mathematical problems (Lawson et al. 2020).

Recent technological developments have led to the emergence of computational tools that can support students in problem-solving and facilitate the transfer of knowledge acquired through solving different mathematical problems (Liljedahl and Cai 2021). One example is GeoGebra, where Santos-Trigo and Moreno-Armella (2016) found that GeoGebra enables students, while solving problems, to verify examples, look for counter examples and investigate special cases. Furthermore, Ng and Cui (2021) examined the collaborative problem-solving practices of a group of students in the fifth and sixth grades of primary school, where the students were asked to solve a series of mathematical problems using a block-based programming language. The authors found that the digital environment supported the students’ algorithmic thinking (Ng and Cui 2021). Furthermore, language models have been recognised as powerful tools that can enhance problem-solving, increase students’ interest, and enrich the learning experience (Chohan and Khan 2024). On the other hand, incorrect answers may cause confusion, while over-reliance on them may not foster students’ critical thinking and problem-solving skills.

## *Mathematics Students’ Misconceptions*

Students’ misconceptions are a central theme in mathematics education and is closely linked to theories of conceptual change. According to this perspective, learners interpret new information through the lens of their prior knowledge and everyday experiences (Tomita 2008). While some prior conceptions support learning, others may conflict with formal mathematical understanding and require restructuring or replacement (Goris and Dyrenfurth 2010). These misconceptions are often robust and can persist over time if not explicitly addressed.

In mathematics education, misconceptions are widely documented across domains and educational levels (Ojose 2015). For example, misconceptions in arithmetic and algebra are often rooted in the misuse of rules or overgeneralization of procedures (Ojose 2015). When left unaddressed, such misunderstandings can negatively affect future learning and limit students’ ability to develop deeper conceptual knowledge (Woodward and Howard 1994). Consequently, effective teaching requires not only identifying incorrect answers but also diagnosing and addressing the underlying misconceptions (Holmes et al. 2013). Mathematics is considered one of the most difficult subjects to learn as it requires strong reasoning ability and abstract thinking. Earlier research studies have shown that mathematics is a particularly demanding subject and that students’ performance in terms of their grades and their substantive understanding of the subject is not particularly satisfactory (Mohyuddin and Khalil 2016).

Students’ difficulties in learning mathematics are mainly influenced by perceptions of mathematics, teachers’ teaching strategy and the difficulty of materials (Subanji 2015). A misconception is one of the learning problems in which the concepts explained by teachers are not fully understood or accepted by students. In particular, a misconception is an inaccurate definition of a concept, the use of an erroneous concept, or a connection between erroneous concepts (Maryati and Priatna 2018). According to El Walida and Hasana (2020) the learning of mathematics is ”cumulative” that is, the new knowledge acquired by the student is linked to the previous knowledge. Therefore, if a student is unable to assimilate and accommodate the new knowledge, then a gap in the understanding of the concept is created which leads to misunderstandings or mathematical misconceptions. Misconceptions can be caused by teachers, students themselves, teaching styles, textbooks, the learning context (Suparno 2013), students’ cognitive development, limitations of thinking and reasoning, as well as students’ interest in learning specific concepts (El Walida and Hasana 2020). Previous studies have suggested that errors and misconceptions can occur at any stage in the formation of a concept. Specifically, Kshetree et al. (2021) report that misconceptions can arise through interiorization, condensation of newly acquired concepts with older ones and reification of a concept. An in-depth analysis of misconceptions is required in order to identify the types of misconceptions in a timely manner. In particular, teachers should focus on three important areas which are (a) the categories of misconceptions and mistakes, (b) the reasons that cause mistakes and misconceptions and on (c) measures and strategies for dealing with mistakes and misconceptions (Kshetree et al. 2021). However, there are several ways to detect students’ misconceptions such as (a) conducting a diagnostic test at the beginning of the lesson, (b) providing well-structured tasks, (c) providing immediate feedback, (d) using flipped questions, (e) asking direct questions to students (El Walida and Hasana 2020). Furthermore, there are tools in the literature that guide the identification of student misconceptions, such as the SOLO (Structure of the Observed Learning Outcome) model. The SOLO model assesses students’ intellectual abilities, which includes learning rate, reasoning, abstract thinking, and the ability to make connections between ideas (Abakah and Brijlall 2024).

A substantial body of research has examined the nature and causes of mathematical misconceptions. Recent work by Kuserawati et al. (2025), based on a systematic review of 30 studies, identified several contributing factors, including weak foundational knowledge, ineffective instructional approaches, limited learning resources, and insufficient teacher feedback. Similarly, Aleifat and Tabieh (2025) conducted a comprehensive literature review and identified 23 types of misconceptions, which they categorized into general mathematics, algebra, trigonometry, and calculus. However, much of this research has focused primarily on identifying misconceptions rather than developing effective strategies for explaining and correcting them (Ay 2017).

Empirical studies further highlight the prevalence and impact of misconceptions. For instance, Mohyuddin and Khalil (2016) report widespread misunderstandings among primary school students across multiple mathematical domains. Specifically, Mohyuddin and Khalil (2016) used the mathematics curriculum from class 1 to 4 to develop a test that covered all the conceptual areas of mathematics concerning those grades. The study involved 248 fifth-grade students from 12 schools in the Faisalabad district. The results of their study showed that all conceptual areas (Fractions, Operations on Fractions, Numbers, Operations on Numbers, Decimals, Measurement, Information Handling, and Geometry) exhibited a large number of misconceptions and errors (Mohyuddin and Khalil 2016). In parallel, research on teacher knowledge demonstrates that targeted professional development can improve educators’ ability to diagnose misconceptions and provide appropriate instructional interventions (Holmes et al. 2013).

Despite this extensive body of work, relatively few empirical studies have explored scalable approaches for generating high-quality explanations of misconceptions (Mohyuddin and Khalil 2016;

Holmes et al. 2013). Providing timely and pedagogically effective feedback remains a significant challenge, particularly in large or resource-constrained educational settings. This limitation motivates the exploration of AI-based approaches, such as SLMs, as potential tools for supporting the diagnosis and explanation of students’ misconceptions. In this study, we address this gap by empirically evaluating the ability of SLMs to generate explanations that align with expert teacher judgments.

## *Resource-Efficient Educational AI*

There is an urgent need for a change in the way GenAI is developed and expanded, as the current trajectory focuses on creating larger and more complex models that create barriers to innovation, accessibility and resource-constrained environments. In addition, training large models requires huge amounts of energy, slows down performance and increases emissions. A key strategy for optimisation is to replace LLMs with smaller, fine-tuned models that have been optimised for specific tasks (Verdadero et al. 2025).

SLMs are increasingly recognized as a resource-efficient alternative to LLMs, offering advantages in terms of computational cost, energy consumption, and deployability (UNESCO 2024). These characteristics make SLMs particularly attractive for educational institutions seeking to implement scalable and locally deployable AI systems. In contrast to LLMs, SLMs can operate effectively on less powerful hardware, enabling on-device processing and greater control over student data. Moreover, when combined with techniques such as pattern-exploiting training, SLMs can achieve performance comparable to larger models on specific tasks (Schick and Schutze¨ 2021). However, there is a limited number of surveys investigating the performance of SLMs in education. Dikici and Bilgin (2026) conducted a review of the applications of SLMs in various educational fields (programming, mathematics, science education, medical and health education, financial literacy, and language instruction). Through the analysis of the current situation, the authors concluded that the most important architectures include CodeLlama for programming education, Llama 2 for medical education and EBERT for mathematics education (Dikici and Bilgin 2026).

Recent research has begun to explore the role of SLMs in educational contexts, particularly within STEM domains. Ghorbani and Fattahi (2025) demonstrate how SLMs can support physics and photonics education in low-infrastructure environments through offline tutoring systems, highlighting their potential to reduce educational inequalities. Similarly, Scaria et al. (2025) analyze the reasoning capabilities of SLMs in high-school physics and find that, although models often produce correct answers, their reasoning processes may be incomplete or inconsistent, raising concerns about their reliability for instructional use. Complementary work by Srivastava et al. (2025) further examines the limits of SLM reasoning, showing that correct outputs do not necessarily reflect robust underlying understanding, particularly in multi-step problem-solving tasks.

Recent literature shows increased interest in SLMs in education as an alternative to LLMs. More recently, Koutcheme et al. (2026) investigated how a trained SLM with 3B parameters (Qwen-2.5Coder-3B) can generate diagnostic feedback with similar performance to larger models. The authors applied the model to an online programming course and its feedback quality was compared to the Llama3.1-8B and GPT-4.1 models. The evaluation process, however, was carried out by 53 teaching assistants as well as through automated evaluation with an LLM. The results of their study showed that SLMs can provide targeted feedback in large-scale educational settings even though LLMs still outperform in a more comprehensive and in-depth diagnostic feedback (Koutcheme et al. 2026). Moreover, Lane and Kageler (2026) presented CSTutorBench, a benchmark for evaluating language models as IT teachers which included 17 questions based on different scenarios. Responses were collected through Ollama and scored using Claude Sonnet 4 (LLM-as-judge) and a human reviewer. Lane and Kageler (2026) showed that the number of parameters is not the main factor for SLM performance as 4B gemma4:e4b exceeded 27B gemma3 in performance (72% and 69% respectively). Furthermore, Reza et al. (2025) introduced a teacher-centric architecture, utilizing 3B–7B parameter SLMs (Llama 3.2 3B, Neural-Chat 7B, Qwen2.5 7B, and Gemini 2.5 Pro) and locally deployable LLMs to generate physics instructional content and assist in scoring processes. The authors conducted a qualitative assessment using Gemini 1.5 Flash as a proxy for a human expert to evaluate generated exercises (Reza et al. 2025). Reza et al. (2025) showed that SLMs can provide useful performance for targeted educational tasks. This conclusion complements the study by Koutcheme et al. (2026) who showed that the performance of SLMs is often limited without targeted training in order to be effective in classrooms. Another study by Garcia (2025) demonstrated that the use of SLM LLaMA-3.1-8B with RAG can help educators identify student challenges in the lesson through topic modelling, thus enabling data-driven course improvement. In particular, Garcia (2025) focused on analysing reflections from the whole class to help teachers in curriculum design and intervention strategies.

In the context of mathematical reasoning, recent studies have demonstrated that SLM performance can be substantially improved through targeted training strategies. Guan et al. (2025) show that small models can approximate advanced reasoning behaviors when combined with search-based techniques and reward modeling, while Mitra et al. (2024) introduce Orca-Math, illustrating how iterative preference learning with relatively small datasets can enhance mathematical reasoning performance. Additional work indicates that SLMs can achieve competitive results on benchmark datasets, with models such as Qwen 1.5B reaching high levels of accuracy (Lightman et al. 2023). Importantly, recent findings emphasize that data quality and diversity, rather than scale alone, play a critical role in improving reasoning capabilities (Ye et al. 2025; Muennighoff et al. 2025). Another important study is by Zhu et al. (2024) who examined the dissemination of LLMs’ capabilities to SLMs in terms of mathematical reasoning capabilities. For this purpose, the authors used the Equation-of-Thought Distillation technique (EoTD) which represented the process of reasoning through equations (Zhu et al. 2024). The results of their study showed that EoTD significantly improved the reasoning capabilities of SLMs. Similarly, Fu et al. (2023) investigated the improvement of the math reasoning capabilities of SLMs using the GSM8K dataset (as seed dataset). The authors concluded that although smaller models (less than 10b parameters) have limited capacity if this capacity is specialized in a particular task, SLMs can achieve significant improvements in performance (Fu et al. 2023).

Despite these advances, important challenges remain. In particular, evaluating the correctness and reliability of model-generated reasoning becomes increasingly difficult as models grow more capable (Azerbayev et al. 2023). Moreover, existing work has largely focused on benchmark performance, with limited attention to pedagogically meaningful tasks such as providing feedback or explaining students’ misconceptions. As a result, there is a lack of empirical evidence on how SLMs perform in authentic mathematics education scenarios. This study addresses this gap by providing a comprehensive evaluation of SLMs in both problem-solving and the explanation of students’ misconceptions.

## Research Design Overview

Our experimental design is intended to assess the performance of SLMs in two complementary educational tasks, namely *mathematical problem solving* and the *explanation of students’ misconceptions*. Specifically, our study consisted of two stages. **Stage 1 (addressing RQ1)** examines the performance of SLMs in solving mathematical problems, whilst **Stage 2 (addressing RQ2)** investigates the performance of SLMs in explaining students’ misconceptions in mathematical problems through evaluation by human experts. In our study, we conducted experiments using mathematical word problems (Stage 1) and misconceptions in mathematics dataset (Stage 2), GSM8K (Cobbe et al. 2021) and EEDI (Jules King 2024) respectively and evaluated the performance of three widely used open-source SLMs: (a) *Llama 3.2 3B Instruct* (Touvron et al. 2023), (b) *Phi-4 Mini Instruct* (Maillard 2025), and (c) *Qwen 2.5 7B Instruct* (Ghorbani and Fattahi 2025; Maillard 2025). These models were selected because they represent recent instruction-tuned SLMs with relatively small parameter sizes while demonstrating strong reasoning and mathematical capabilities (Liu et al. 2025b). In addition, their open-source nature and modest computational requirements make them suitable candidates for deployment in resource constrained educational environments. This section describes the ***datasets*** and ***foundational models*** used in our study, provides an overview of the proposed ***pipeline***, and describes the approach followed for the ***evaluation***.

### *Datasets*

**GSM8K dataset** (Cobbe et al. 2021) is one of the most widely used benchmarks for evaluating the mathematical reasoning capabilities of language models due to the quality and diversity of its problems (Liu et al. 2023). The dataset consists of elementary-level mathematical word problems that require multi-step reasoning and knowledge of basic mathematical operations (He et al. 2024). Unlike datasets that require advanced mathematical knowledge, GSM8K focuses on problems that can be solved using fundamental mathematical concepts, making it particularly suitable for evaluating reasoning processes rather than specialized domain knowledge (Lu et al. 2023; He et al. 2024). As language models increasingly approach human-level performance on several tasks, reliable benchmarks are essential for assessing their strengths and limitations (Phan et al. 2025). In this study, we use GSM8K to evaluate the ability of SLMs to generate correct answers to mathematical problems, which reflects their potential to support content creation and problem-solving assistance in mathematics education. The performance of the SLMs was assessed on the 1,319 questions included in the publicly available GSM8K test set.

In addition, we used the **EEDI Mining Misconceptions in Mathematics dataset** (Jules King 2024), which contains annotated distractors to multiple-choice questions together with annotated misconceptions. This dataset is particularly valuable for educational research, as it provides insight into common conceptual misunderstandings encountered by learners. By including incorrect student answers and their associated misconceptions (see Figure 1), EEDI enables the evaluation of whether AI models can identify and explain students’ mistakes—an important capability for intelligent tutoring systems and AI-assisted learning tools. In our study, we focused on evaluating explanations for 29 student misconceptions, which were assessed by mathematics teachers through a human evaluation process. Human evaluation is widely considered one of the most reliable approaches for assessing the pedagogical quality of AI-generated explanations, although it requires significant time and domain expertise (Huidrom and Belz 2025).

## *Foundational models*

Our study includes the following foundational models:

- **Llama 3.2 3B Instruct** (Touvron et al. 2023) is an SLM developed by Meta AI. As part of the third generation of the Llama family, it demonstrates improved instruction-following and reasoning capabilities compared to earlier versions (Mansha 2025). Llama 3.2 3B Instruct is a lightweight, text only, instruction-tuned model with 3 billion parameters, trained on multilingual dialogue and general text data. Its compact architecture allows efficient deployment on devices with limited computational resources, such as edge or mobile hardware (Meta 2024).
- **Phi-4 Mini Instruct** (Maillard 2025; Abouelenin et al. 2025) is a fourth-generation Phi model released by Microsoft in 2024 (Maillard 2025). The model contains approximately 3.8 billion parameters and is designed to provide strong instruction-following and reasoning capabilities while maintaining low computational requirements. Its training process combines synthetic data with curated public web data, followed by instruction tuning to improve alignment, safety, and response quality (Abouelenin et al. 2025). Due to its strong reasoning abilities and efficiency, Phi-4 Mini Instruct is well-suited for tasks involving mathematics, coding, and logical reasoning.
- **Qwen 2.5 7B Instruct** (Ghorbani and Fattahi 2025; Yang et al. 2024; Maillard 2025) developed by Alibaba Group (Yang et al. 2024). With 7 billion parameters, it represents a balance between computational efficiency and model capability. Qwen 2.5 7B Instruct is instruction-tuned for multilingual generation and reasoning tasks and supports 29 languages (Team 2024). Its strong reasoning performance and multilingual capabilities make it a suitable candidate for evaluating the effectiveness of SLMs in educational contexts.

## *Pipeline*

Our experimental pipeline uses prompt templates to generate answers to mathematical problems from the EEDI (see Figure 2) and GSM8K datasets using open-source models that were fine-tuned and executed on an NVIDIA DGX Spark AI supercomputer (see Figure 3). We fine-tuned the foundational models with zero-shot Chain-of-Thought (CoT) prompting (Kojima et al. 2022). The models were trained on mathematical problems from the GSM8K training set (see Figure 6) and on explanations of mathematical misconceptions from the EEDI training set (see Figure 2). Each model was fine-tuned separately on the GSM8K and EEDI datasets.

To adapt the models to the target tasks, we employed parameter-efficient fine-tuning techniques, specifically QLoRA (Dettmers et al. 2023). QLoRA extends the Low-Rank Adaptation (LoRA) approach by quantizing model weights to 4-bit precision, significantly reducing memory requirements while maintaining model performance (Hu et al. 2022). In LoRA-based training, the original model weights remain frozen while low-rank adaptation matrices are introduced into the attention layers. This approach enables efficient fine-tuning of large models under limited computational resources (Mansha 2025). All three models were fine-tuned with QLoRA for 1,500 steps on a NVIDIA DGX Spark. For GSM8K, the target output was the final numeric answer to each problem, while for EEDI, the target output was an explanation of the misconception corresponding to the incorrect answer. Training on EEDI took 1 h 20 min for Llama 3.2 3B, 1h 23 minutes for Phi-4-mini and 2 h 26 min for Qwen2.5 7B, while training on GSM8K took 1 h 40 min, 1 h 39 min and 2 h 58 min, respectively. During finetuning, Llama, Phi and Qwen reached a peak GPU memory usage of 7 GB, 9 GB and 12 GB, respectively, and generated 35, 30 and 15 tokens/second during inference. Llama, Phi and Qwen required roughly 6, 7 and 13 seconds per

GSM8K question, respectively, and about 1–2.5 seconds per question on the EEDI dataset. Training used a sequence length of 4096 tokens, a learning rate of 0.0001, a batch size of 16, 5 epochs, the Paged AdamW optimizer, and a LoRA rank of 64. The fine-tuned GSM8K model was trained on the 7,473 examples from the training split and evaluated on the test split, and hence, no evaluation questions were used during training. The fine-tuned EEDI model was trained on 5,364 examples from an external train dataset and evaluated on the held-out test set. In both datasets, models were trained with an effective batch size of 16 for 1,500 and checkpoints saved every 200 steps. The final checkpoint was used for all evaluations. For evaluation, we used greedy decoding (no sampling and no beam search) with a maximum of 512 new tokens and a batch size of 1. All runs used a fixed random seed of 42. Based on the method of Eimler et al. (2026) for evaluating all three SLMs for one example, the total computational cost was 14 TFLOPS which resulted in approximately a total carbon intensity of 0.085 grams of $CO_2$ while for a 90B LLM 0.546 grams of $CO_2$ and 180 TFLOPS are needed.

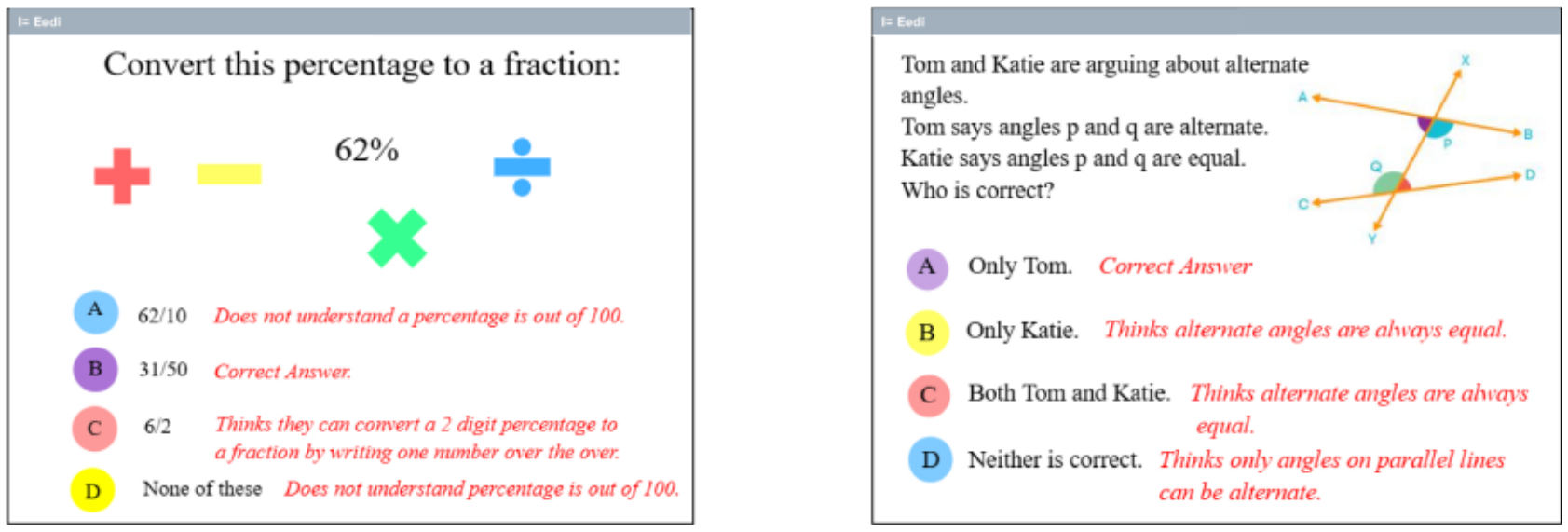

**Figure 1.** Examples of EEDI questions including correct/incorrect student answers (A, B, C, D) and their associated misconceptions.

**EEDI Training Dataset**

**Example 1**

<|im_start|>**system**
You are a helpful Mathematics teacher. Identify and explain step by step the misconception behind the Incorrect Answer.
<|im_end|>

```
<|im_start|>user
Question: Lucy and Mark are discussing the output of this Function Machine:
Lucy claims the output is: \\( 5(n + 2) \\)
Mark claims the output is: \\( 5n + 10 \\)
Who is correct? ![A function machine with input n and operations add 2, multiply by 5]()
Incorrect Answer: Only Lucy
Correct Answer: Both Lucy and Mark
<|im_end|>
```

<|im_start|>**assistant**
Misconception: Does not realize that distributing the 5 gives the same result as evaluating the expression.
<|im_end|>

**Example 2**

<|im_start|>**system**
You are a helpful Mathematics teacher. Identify and explain step by step the misconception behind the Incorrect Answer.
<|im_end|>

<|im_start|>**user**
Question: Emily is calculating the answer to:
\\[\n50 \\div 6\n\\]
She reports the answer as \\( 8 \\) remainder \\( 2 \\).
What is the exact value of that remainder?
Incorrect Answer: \\( 0.67 \\)
Correct Answer: \\( 2 \\)
<|im_end|>

<|im_start|>**assistant**
Misconception: Incorrectly calculates the decimal equivalent of the remainder from the division.
<|im_end|>

**Figure 2.** Example of the questions and answers in EEDI training dataset. The figure shows examples of the prompt templates used (system, user and assistant prompts).

## *Evaluation*

The evaluation of the fine-tuned models on the GSM8K dataset was performed automatically using the correctness of the final numeric answers generated by the models. For both GSM8K and EEDI tasks, we employed a zero-shot prompt template during inference, as this approach provides a strong baseline performance while reducing the risk of overfitting (He et al. 2024).

The evaluation of the models on the EEDI dataset was conducted through a human expert assessment involving thirty mathematics educators. Participants engaged in a blind evaluation process in which they assessed 29 model-generated explanations associated with randomly selected mathematical problems and corresponding student misconceptions. The evaluation was administered through an online questionnaire that collected demographic information (country, gender, teaching experience, and educational level) and included 29 items. For each item, participants were presented with: (a) a description of a mathematical problem, and (b) an incorrect student response (both from the EEDI dataset), and (c) four explanations of the underlying misconception (one ground-truth explanation and three model-generated explanations produced by Qwen 2.5 7B Instruct, Llama 3.2 3B Instruct, and Phi-4 Mini Instruct) (see Figure 4). Educators were asked to select all explanations that correctly identified the student’s misconception. The participant group consisted of 24 educators from Cyprus and six from Sweden. Fifteen participants were male, and fifteen were female. Most educators (76.7%) had between 5 and 10 years of mathematics teaching experience, while 10% reported more than 20 years of experience. Three participants had 14 years of experience and one had less than one year of experience teaching mathematics. In terms of educational background, the majority (70%) held a master’s degree, whereas six participants (20%) held doctoral degrees in mathematics-related fields. Overall, the sample represents a group of educators with substantial teaching experience and strong academic backgrounds. The mean questionnaire completion time was 52 minutes and 15 seconds.

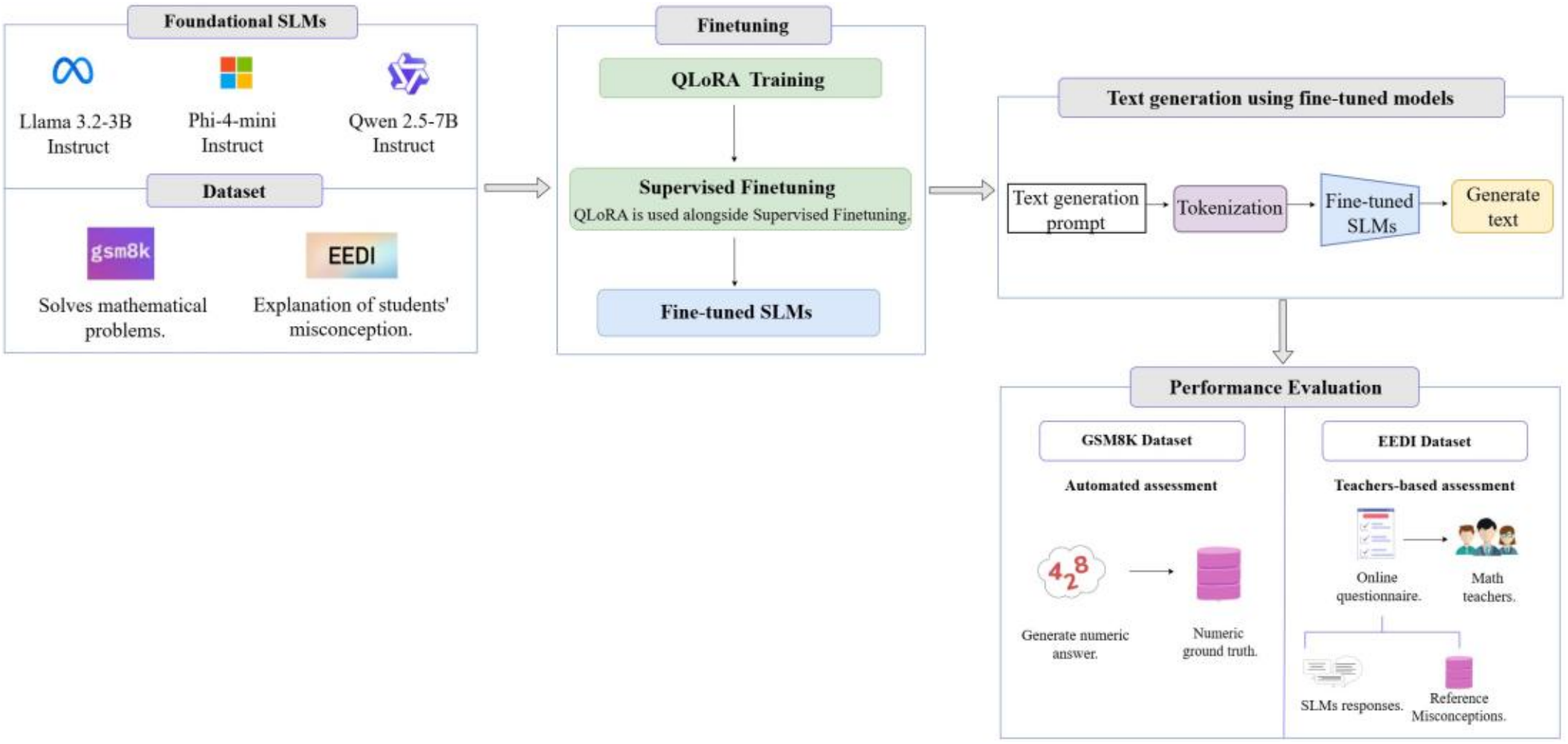

**Figure 3.** Overview of the pipeline for our small language models.

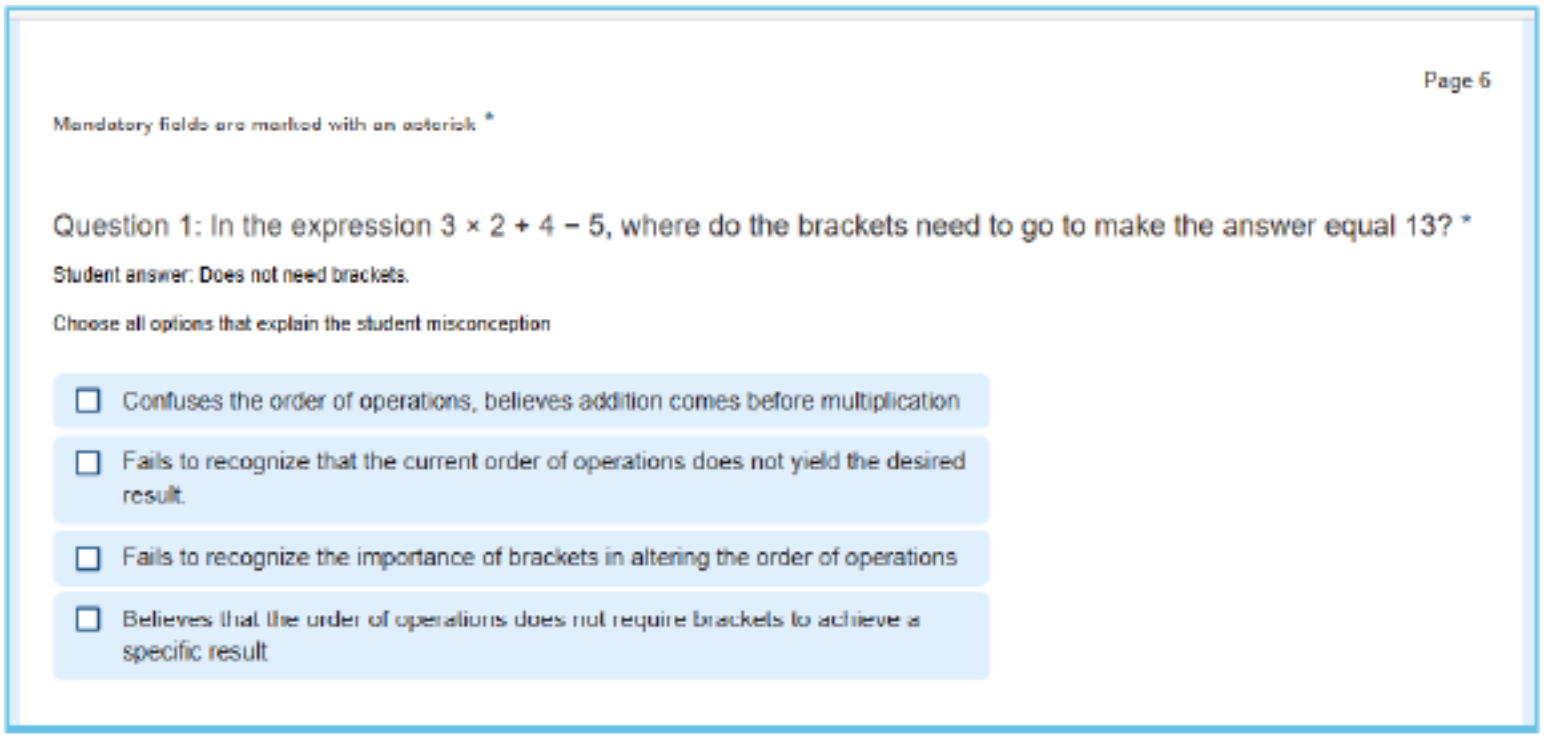

Page 6

Mandatory fields are marked with an asterisk *

Question 1: In the expression 3 × 2 + 4 − 5, where do the brackets need to go to make the answer equal 13? *

Student answer: Does not need brackets.

Choose all options that explain the student misconception

☐ Confuses the order of operations, believes addition comes before multiplication

☐ Fails to recognize that the current order of operations does not yield the desired result.

☐ Fails to recognize the importance of brackets in altering the order of operations

☐ Believes that the order of operations does not require brackets to achieve a specific result

**Figure 4.** Example of a question from the questionnaire regarding the EEDI dataset together with the four potential answers are presented (the ground truth, and three generated answers from Qwen 2.5 7B Instruct, Llama 3.2 3B Instruct, Phi 4 mini Instruct).

Participants were informed in writing about the purpose and procedures of the study, and informed consent was obtained prior to participation. All participants were assured of the confidentiality and anonymity of their data, and were informed of their right to withdraw from the study at any time without providing a reason.

## Stage 1: Validation of SLMs’ mathematical reasoning abilities (RQ1).

### *Data Analysis*

To examine SLMs’ ability to generate answers, we evaluated the performance of the fine-tuned models with 1,319 questions from the GSM8K test set. Since the answers provided by the SLMs were numerical, an automatic evaluation of their performance was conducted.

### *Results*

The results indicate that Qwen 2.5 7B Instruct and Phi-4 Mini Instruct achieve comparable performance, with accuracies of 92.19% and 88.70%, respectively, while Llama 3.2 3B Instruct exhibits the lowest performance (see Table 1). This outcome is consistent with its smaller model size (3B parameters), which may limit its capacity for complex reasoning tasks. In comparison with the LLM versions of the models in our study, such as Llama 3.1 405B Instruct, Qwen 2.5 72B Instruct, and Phi 3.5 MoE 60B Instruct, report accuracies of 96.8%, 95.8% and 88.70%, respectively, in the GSM8K dataset [1]. We observe that the performance of the fine-tuned Phi-4 mini is identical to that of the Phi 3.5 MoE 60B which suggests that in some cases SLMs can match the performance of LLMs on specific educational tasks, such as mathematical problem solving.

Figure 5 shows the confusion matrices regarding the models’ performance in the GSM8K test set. Llama 3.2 3B had the lowest performance as it answered wrongly on 265 questions compared to 103 and

[1] https://llm-stats.com/benchmarks/gsm8k

149 questions for Qwen and Phi respectively. Only 64 questions were answered wrongly by Phi and Qwen. Overall, these findings support RQ1, indicating that SLMs—particularly Qwen 2.5 7B Instruct can effectively generate answers to students’ mathematics questions, achieving solid performance despite their relatively small size, as well as the need for further research to improve the models’ ability in mathematical reasoning.

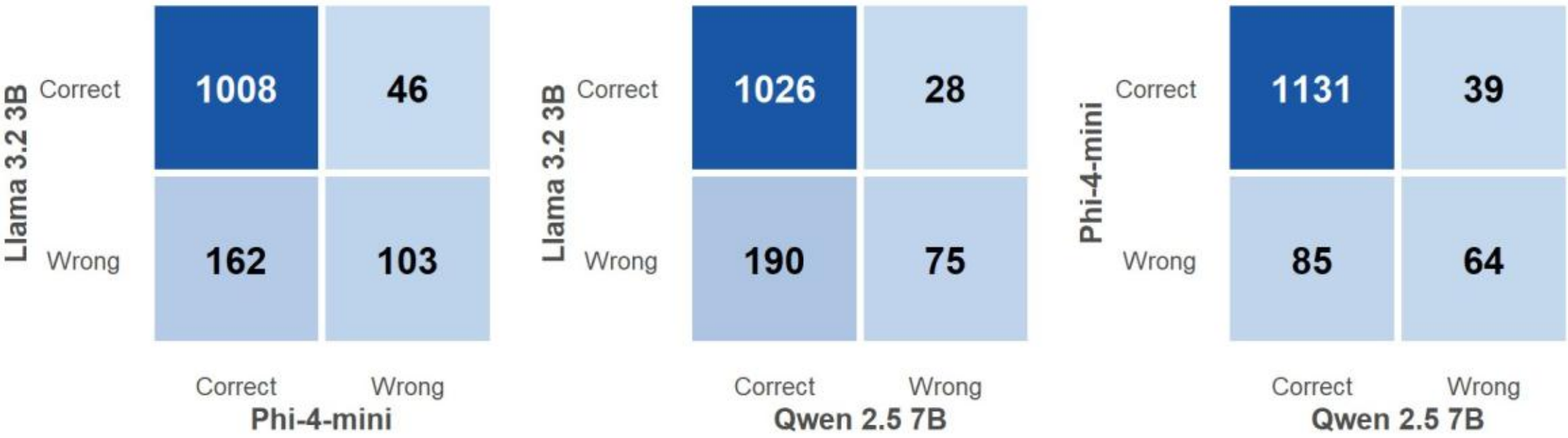

**Figure 5.** Confusion matrices illustrating the inter-rater agreement and disagreement between Llama 3.2 3B, Phi-4-mini, and Qwen 2.5 7B on the GSM8K test set (N = 1,319).

**Table 1.** Performance evaluation of the foundational and fine-tuned models on the GSM8K dataset.

| | Correct | Accuracy |
|---|---|---|
| Llama 3.2 3B (foundational) | 1042/1319 | 79.00% |
| Llama 3.2 3B (fine-tuned) | 1054/1319 | 79.91% |
| Phi-4-mini (foundational) | 1178/1319 | 89.31% |
| Phi-4-mini (fine-tuned) | 1170/1319 | 88.70% |
| Qwen 2.5 7B (foundational) | 1197/1319 | 90.75% |
| Qwen 2.5 7B (fine-tuned) | 1216/1319 | 92.19% |

**GSM8K Training Dataset**

**Example 1**

<|im_start|>**system**
You are a math reasoning assistant. Solve problems step-by-step and give the final numeric answer.
<|im_end|>

<|im_start|>**user**
A concert ticket costs $40. Mr. Benson bought 12 tickets and received a 5% discount for every ticket bought that exceeds 10. How much did Mr. Benson pay in all?
<|im_end|>

<|im_start|>**assistant**
Mr. Benson had a 5% discount for each of the 12 - 10 = <<12-10=2>>2 tickets.
So, those two tickets had a $40 x 5/100 = $<<40*5/100=2>>2 discount each.
Hence, each ticket cost $40 - $2 = $<<40-2=38>>38 each.
Thus, two discounted tickets amount to $38 x 2 = $<<38*2=76>>76.
And the other ten tickets amount to $40 x 10 = $<<40*10=400>>400.
Hence, Mr. Benson paid a total of $400 + $76 = $<<400+76=476>>476.
#### 476
<|im_end|>

**Example 2**

<|im_start|>**system**
You are a math reasoning assistant. Solve problems step-by-step and give the final numeric answer
<|im_end|>

<|im_start|>**user**
On a school trip to the seashore, Alan and his friends collected shells. Alan collected four times as many shells as Ben did. Ben got a late start and only collected a third of what Laurie did. If Laurie collected 36 shells how many did Alan collect?
<|im_end|>

<|im_start|>**assistant**
Ben collected 36/3=<<36/3=12>>12 shells
Alan collected 12*4=<<12*4=48>>48 shells
#### 48
<|im_end|>

**Figure 6.** Example of the questions and answers in GSM8K training dataset. The figure shows examples of the prompt templates used (system, user, and assistant prompts).

## Stage 2: Human-based evaluation of SLMs for explaining students’ misconceptions in mathematics (RQ2).

### *Data Analysis*

To examine SLMs’ ability to identify and explain students’ misconceptions in mathematics (EEDI dataset), we fitted a linear mixed-effects model with educator ID as a random intercept; the dependent variable was the number of explanations each educator accepted across the 29 items, and the independent variable was explanation source (the three SLMs and the dataset reference), with the dataset reference serving as the reference category. We then identified statistically significant effect estimates and interpreted them as the average change in total score for each SLM relative to the dataset reference. Additionally, we computed the human majority responses (Wei et al. 2025b) for each item, defining an answer as positive when at least fifteen participants rated it positively, and compared these majority judgments between the models and the reference explanations. Thirty educators took part in a blind evaluation process, assessing 29 randomly selected mathematical problems consisting of 29 associated misconceptions and 87 model-generated explanations in a randomized order, resulting in 3,480 binary judgments. These 29 items were not used to fine-tune the models. Inter-rater agreement was assessed using Gwet’s AC1, which is less sensitive to imbalanced category prevalence than kappa-based measures (Wongpakaran et al. 2013); the agreement was at an acceptable level (AC1 = 0.73, 95% CI [0.67, 0.80]). Furthermore, based on the human responses, we analyzed the performance of each model across four branches of mathematics: *arithmetic, algebra, statistics, and geometry*.

## *Results*

***Accuracy of SLMs on students’ misconceptions in mathematics.*** The corresponding mean scores for Llama 3.2 3B Instruct, Qwen 2.5 7B Instruct, and Phi-4 Mini Instruct were 19.87 (SD = 4.3), 15.9 (SD = 3.4), and 7.37 (SD = 3.7), respectively. Figure 7 demonstrates the total score distribution across the generating models. To examine differences between the models’ generated explanations and the reference explanation, we conducted inferential statistical analysis. The significance level was set at $\alpha = 0.05$. The null hypothesis was not rejected when the $p$-value was greater than or equal to 0.05, and rejected otherwise.

- $H_0$: *There is no statistically significant difference between the performance of SLMs and the reference explanation.*
- $H_1$: *There is a statistically significant difference between the performance of SLMs and the reference explanation.*

The linear mixed-effects analysis showed that all three models received significantly lower acceptance scores than the dataset reference explanations at $\alpha = 0.05$ (see Table 2). The estimated differences were -5.60 explanations for Llama (95% CI [-7.48, -3.72]), -9.57 for Qwen (95% CI [-11.45, -7.68]), and -18.10 for Phi (95% CI [-19.98, -16.22]). These findings indicate that, although educators accepted many model-generated explanations, all three models fell below the reference explanations in educator-judged correctness. However, Llama 3.2 3B Instruct showed the smallest estimated effect (-5.60) compared to Qwen 2.5 7B Instruct and Phi-4 Mini Instruct (see Table 2). We observe that Qwen 2.5 7B Instruct achieves the highest accuracy on GSM8K, whereas Llama 3.2 3B, the smallest model and the weakest on that benchmark, produced the misconception explanations that educators accepted most often. The performance of the models therefore changed across the two tasks, suggesting that benchmark accuracy alone is not a reliable guide to selecting a model for diagnostic feedback (see Table 3).

Figure 8 presents pairwise comparisons in terms of wins, draws, and losses across models. When comparing Llama 3.2 3B Instruct with Phi-4 Mini Instruct, both models produced identical outcomes in 31.1% of the questions. Phi-4 Mini Instruct outperformed Llama 3.2 3B Instruct in 12.9% of cases, and Llama 3.2 3B Instruct achieved correct answers in 56% of cases while Phi-4 Mini Instruct failed. In the comparison between Qwen 2.5 7B Instruct and Llama 3.2 3B Instruct, both models produced the same answer in 50% of the questions. Llama 3.2 3B Instruct outperformed Qwen 2.5 7B Instruct in 31.8% of cases, while Qwen 2.5 7B Instruct outperformed Llama 3.2 3B Instruct in 18.2% of cases. Finally, when comparing Qwen 2.5 7B Instruct with Phi-4 Mini Instruct, the models agreed on 52.4% of the questions. Phi-4 Mini Instruct outperformed Qwen 2.5 7B Instruct in 9.1% of cases, whereas Qwen 2.5 7B Instruct achieved correct answers in 38.5% of cases where Phi-4 Mini Instruct failed.

**Table 2.** Results of the inferential statistics. *** indicates $p < .001$.

| | **Estimated Effect (95%CI)** | **p-value** |
| --- | --- | --- |
| Qwen 2.5 7B Instruct | -9.57 (-11.45, -7.68) | **<.001***** |
| Llama 3.2 3B Instruct | -5.60 (-7.48, -3.72) | **<.001***** |
| Phi 4 mini Instruct | -18.10 (-19.98, -16.22) | **<.001***** |

**Table 3.** Final-answer accuracy on GSM8K and educator acceptance of explanations by fine-tuned model.

| **Fine-tuned model** | **Correct final answer on GSM8K** | **Mean explanations accepted per educator (out of 29)** |
| --- | --- | --- |
| Qwen 2.5 7B | 92.19% | 15.90 (55%) |
| Phi-4 Mini | 88.70% | 7.37 (25%) |
| Llama 3.2 3B | 79.91% | 19.87 (69%) |
| EEDI reference | — | 25.47 (88%) |

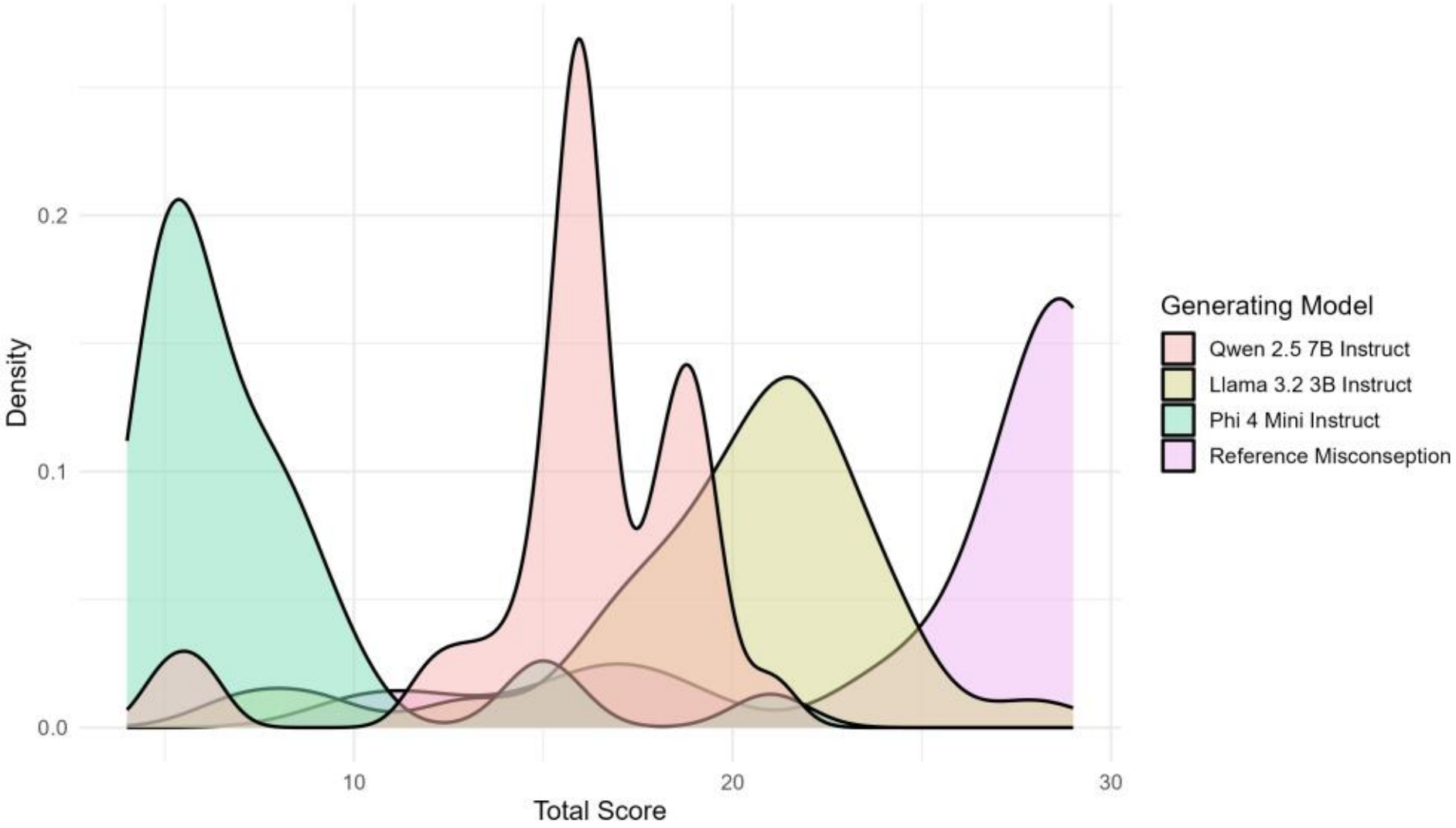

**Figure 7.** Total score distribution across generating models. Among all SLMs, Llama demonstrates higher mean total score compared to the other models. Phi shows the lowest mean total score among the models.

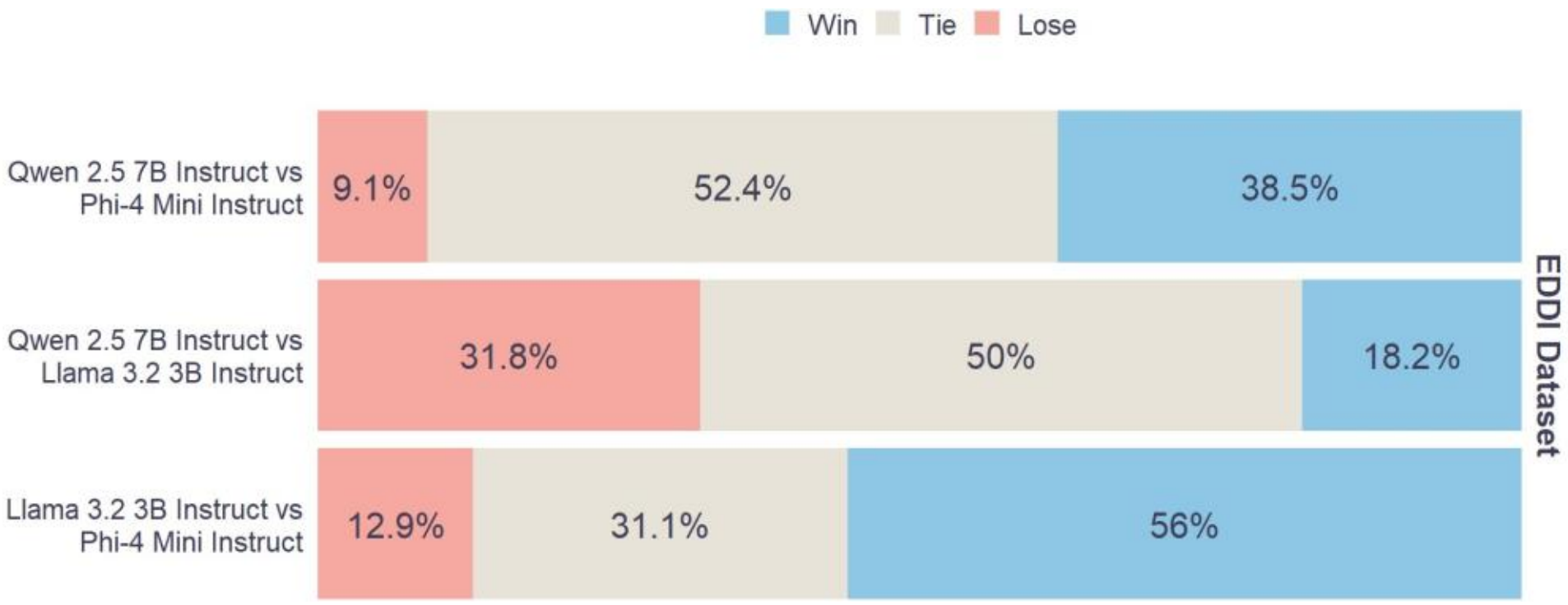

**Figure 8.** Win, loss and tie ratio between the fine-tuned models on the EEDI dataset.

***Teachers’ insights***. More than 24 educators accepted explanations from all three models for Q1, which concerned the order of operations. In Q1, the explanations linked the incorrect response to a misunderstanding of brackets and operation order. This example illustrates the potential of SLMs to generate initial interpretations of incorrect answers. Table 4 presents selected explanations, educator acceptance counts, and our analysis of their diagnostic specificity. In addition, Table 5 shows the odd ratios from the item level logistic mixed model with item and educators as random intercepts. Our findings indicate that the Lama model was associated with significantly higher odds of acceptance than Qwen (OR = 1.65, 95% CI [1.35, 2.03], $p < .001$), whereas the Phi model was associated with significantly lower odds (OR = 0.34, 95% CI [0.27, 0.41], $p < .001$). The baseline estimate for Qwen was 1.16 [0.87, 1.56] with a $p = 0.308$, indicating that the odds of acceptance are not different that the odds of rejection. Table 6 shows the results regarding the difficulty level of the questions according to the models. According to the educators, Q5, Q6, Q7, Q9, Q10, Q11, Q19, Q20, Q22, and Q23 were not different in difficulty than Q1 for the Qwen, Llama, and Phi models (see Table 6, Appendix).

Almost all of the educators (29 out of 30) accepted Llama’s explanations for Q9, Q10, and Q11. Notably, Q10 and Q11 shared the same question about the area of a trapezium but included different incorrect units. Llama associated these responses with a failure to use square units and confusion between area and volume, respectively. This suggests that the model could distinguish between plausible misunderstandings associated with different responses to the same question illustrating its diagnostic specificity. Such explanations could help teachers formulate diagnostic follow-up questions, although the study did not examine their use in practice.

Almost all of the educators (28 out of 30) also reached consensus on Qwen’s explanations for Q9, Q11, Q14, Q20, Q21 and Q25. Q9 and Q25 identified a misunderstanding of square units and the omission of the parallel-lines condition when reasoning about alternate angles, respectively. The latter illustrates the potential instructional relevance of a specific diagnosis: identifying the missing condition could prompt a teacher to contrast examples involving parallel and non-parallel lines. This is a possible application of the explanation rather than an observed instructional outcome. For Q20 regarding the transformation from $y = f(x)$ to $y = f(x - 3)$, with the incorrect answer “Translation by the vector (0, 3)”, Qwen recognizes that in the incorrect answer the direction of the translation is upwards instead of to the rightwards. Regarding Qwen’s explanation for Q14 and Q25 please refer to Table 4.

The majority judgments in Figure 9, based on acceptance by at least fifteen educators, nevertheless show that model-generated explanations were not consistently accepted. This variability highlights the need for teachers to verify generated interpretations before using them to inform instruction. Moreover, educator acceptance indicates that an explanation was judged appropriate for the response; it does not establish that the explanation captures the reasoning of an individual learner.

Table 7 presents the error patterns that emerged from the thematic analysis. Thematic analysis was selected because is considered important to summarize key features (Braun and Clarke 2006). The words and sentences that had similar conceptual meaning and were important for the research, were classified in groups, while the data of secondary importance have been split from the aforementioned contents. The results from the thematic analysis are presented in Table 7. Figure 10 shows the distribution of the error patterns that emerged from our analysis across models. The error patterns emerged from the acceptance/rejection analysis from the majority of the educators. According to our results, most wrong explanations for the incorrect answers from the models were related to incorrect interpretation. In this study the codification process was performed by two coders, who repeated the process to confirm the validity and credibility of codification. However, in a future study we aim to perform a more rigorous analysis by involving additional coders to assist in the large data analysis process.

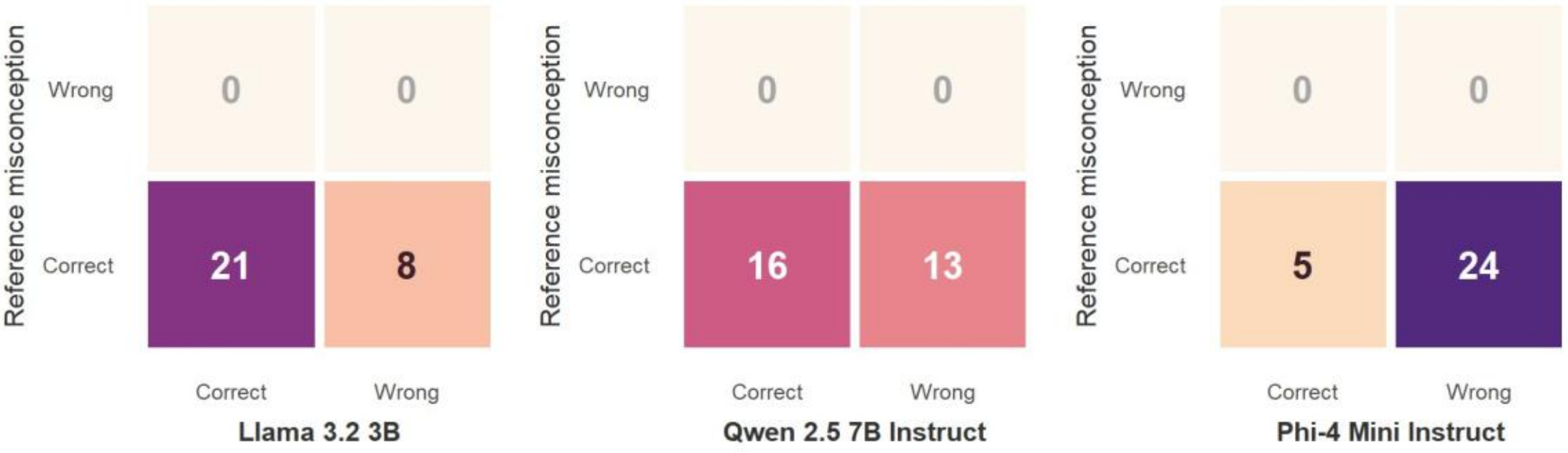

**Figure 9.** Confusion matrices illustrating the agreement and disagreement between the majority responses of teachers for the correct answers and each model’s outputs.

***Accuracy of SLMs across the four branches of mathematics.*** Subsequently, the questions were categorized into four branches of mathematics: *Arithmetic, Algebra, Statistics, and Geometry* in order to examine the performance of each SLM across different mathematical domains (see Table 8). Table 8 reports the proportion of explanations judged correct for each model within each domain, together with the corresponding number of educator ratings. The results of the human evaluation indicate that model performance varies across domains. Acceptance rates varied across models and domains, suggesting possible differences in their relative strengths. These comparisons are exploratory, but indicate that there is a possible need to develop different small models for different mathematical domains. For instance,

Qwen 2.5 7B Instruct demonstrates relatively better performance in statistics and geometry, whereas Llama 3.2 3B Instruct shows consistently robust performance across all four domains.

**Table 4.** Examples of randomly selected questions with corresponding incorrect answer, reference misconception, successful and unsuccessful explanations from the models, and teacher acceptance and analysis.

| Example Question | Incorrect Answer | Reference Misconception | Successful Model Explanation | Unsuccessful Explanation | Teacher Acceptance and Analysis |
| --- | --- | --- | --- | --- | --- |
| **Question 12:** Convert this percentage to a fraction: 62%. | 62/10 | Does not understand that a percentage is out of 100. | **Llama:** Misunderstands how to convert a percentage to a fraction, thinking it is simply a matter of dividing by 10. | **Qwen:** Thinks percentages can be directly converted to fractions without simplification.<br><br>**Phi:** Incorrectly simplifies the fraction instead of reducing it to its simplest form. | **Qwen (3.3%):** Fails to identify that the misconception concerns the meaning of “%” as “out of 100.”<br><br>**Phi (3.3%):** Focuses on the simplification process rather than the meaning of percentage. |
| **Question 14:** 43.2÷10= ... | 0.432 | Divided by 100 rather than 10. | **Qwen:** When dividing by 10, incorrectly moves the decimal point too far to the left. | **Phi:** Confuses the operation of division with multiplication, thinking that dividing by 10 results in a smaller number.<br><br>**Llama:** Misunderstands the placement of the decimal point after division. | **Phi (6.7%):** Interprets the incorrect answer as 432 instead of 0.432, resulting in an incorrect explanation of multiplication by 10 instead of division by 10.<br><br>**Llama (43.3%):** Provides a generally correct explanation, but does not specify that the decimal point was moved too far to the left. |
| **Question 19:** What should replace the star in the equation 4/5 - 1/3 = ⋆/15. | 3 | Does not find a common denominator when adding/subtracting fractions | **Qwen:** Thinks that the numerator can be directly subtracted without finding a common denominator.<br><br>**Llama:** Incorrectly assumes that the answer can be found by simply subtracting the numerators without considering the denominators. | **Phi:** Incorrectly adds the numerators without finding a common denominator. | **Phi (13.3%):** Confuses addition with subtraction of the numerators even though it can identify the general misconception. (common denominator). |
| **Question 25:** Tom and Katie are arguing about alternate angles. Tom says angles p and q are alternate. Katie says angles p and q are equal. Who is correct? | Both Tom and Katie | Thinks alternate angles are always equal. | **Qwen:** Believes alternate angles can be equal without considering the parallel-lines condition.<br><br>**Phi:** Assumes alternate angles are always equal, without considering the lines’ relationship. | **Llama:** Does not understand the definition of alternate angles. | **Llama (16.7%):** Provides a generally correct explanation, but does not specify the underlying misconception. |

**Table 5.** Results of the item-level logistic mixed model, with explanation acceptance/rejection as the outcome, explanation source as the predictor, and educator and item random intercepts. *** $p < .001$.

| Variable | Estimate (95% CI) | p-value |
| --- | --- | --- |
| Qwen 2.5 7B Instruct (Reference) | 1.16 (0.87, 1.56) | 0.308 |
| Llama 3.2 3B Instruct | 1.65 (1.35, 2.03) | **<.001***** |
| Phi 4 mini Instruct | 0.34 (0.27, 0.41) | **<.001***** |

Overall, these findings highlight that SLM performance is domain-dependent, with no single model consistently outperforming others across all areas. This variability suggests that the selection of an appropriate SLM should be informed by the specific mathematical domain. Our results provide important insights about the SLM performance in solving mathematical problems across different mathematical domains.

**Table 7.** The six main error patterns and their explanations.

| Themes | Codes–Questions (Model) | Code explanation |
|---|---|---|
| Overgeneralization (O) | Q3 (Phi), Q5 (Llama), Q16 (Phi) | Generalizes the rule to more cases than it actually applies to (AlBaldawi and Saidat 2011). |
| General explanation (GE) | Q2 (Llama), Q2 (Phi), Q4 (Phi), Q14 (Llama), Q19 (Phi), Q21 (Phi), Q22 (Phi), Q23 (Llama), Q24 (Qwen), Q26 (Phi), Q27 (Phi) | The explanation of the misconception is generic and not specified (Rowland 1998). |
| Conceptualconfusion (CC) | Q5 (Llama), Q16 (Phi), Q16 (Qwen) | Confuses the different mathematical concepts (Liu et al. 2022). |
| Incorrect interpretation (II) | Q4 (Qwen), Q9 (Phi), Q10 (Phi), Q11 (Phi), Q12 (Phi), Q12 (Qwen), Q13 (Phi), Q13 (Qwen), Q14 (Phi), Q15 (Phi), Q15 (Qwen), Q17 (Llama), Q17 (Qwen), Q20 (Phi), Q24 (Phi), Q25 (Llama), Q26 (Qwen), Q27 (Qwen), Q28 (Qwen), Q29 (Phi) | Does not understand the incorrect response and the data (Onwuegbuzie and Daniel 2003). |
| Partially correct (PC) | Q8 (Phi), Q18 (Llama), Q18 (Phi), Q18 (Qwen), Q19 (Phi) | The final explanation is not complete as it does not provide sufficient information (Kolikant and Mussai 2008). |
| Misidentification (M) | Q7 (Phi), Q8 (Llama), Q28 (Phi), Q29 (Qwen) | Incorrectly identifies a mathematical element and answers based on this incorrect identification (Sianturi 2025). |

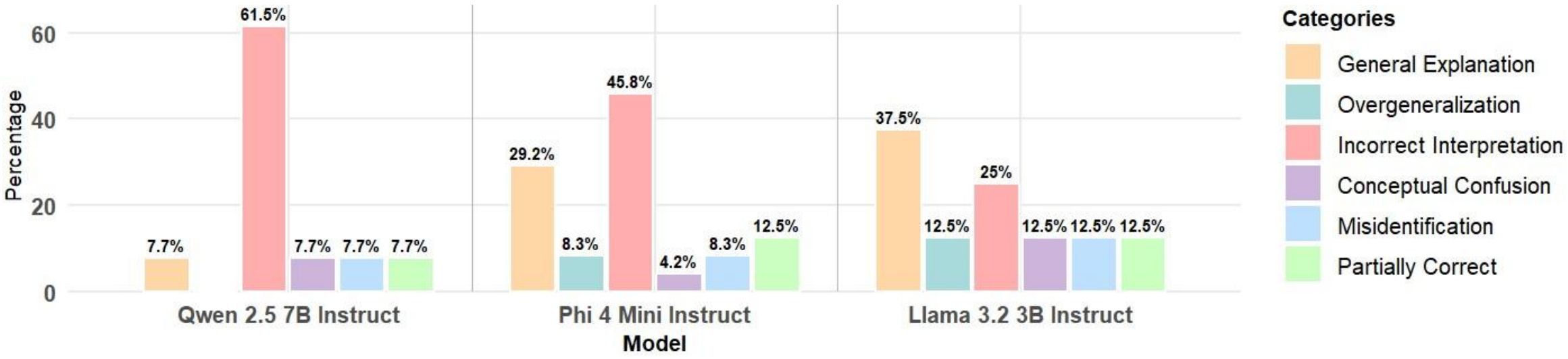

**Figure 10.** Distribution of the error patterns across models among the wrong explanations according to the acceptance/rejection analysis from the educator majority analysis.

**Table 8.** Performance evaluation for each SLM of four branches of mathematics.

| | Qwen 2.5 7B Instruct | Phi-4 Mini Instruct | Llama 3.2 3B Instruct | Rating Denominator |
|---|---|---|---|---|
| **Arithmetic** | 40% | 23% | **60.3%** | 300 |
| **Algebra** | 56.7% | 21.5% | **71.5%** | 270 |
| **Statistics** | **75.6%** | 64.4% | 56.7% | 90 |
| **Geometry** | 64.8% | 17.1% | **81.4%** | 210 |

## Discussion

This study examined the potential of SLMs to support mathematics education, focusing on two pedagogically relevant tasks: *generating answers to mathematical problems* and *explaining students’ misconceptions*. While LLMs have demonstrated strong reasoning capabilities, their increasing scale introduces substantial computational, financial, and infrastructural challenges that may limit their applicability in educational settings, particularly in resource-constrained environments (Zhang et al. 2025b). Moreover, deploying large models on local or edge devices raises additional concerns related to latency, privacy, and data security. Against this backdrop, the present study investigated whether smaller and more resource-efficient models can provide practically useful support for mathematics learning and feedback generation. To address this objective, we evaluated three instruction-tuned SLMs—*Qwen 2.5 7B Instruct*, *Phi-4 Mini Instruct*, and *Llama 3.2 3B Instruct*—across two mathematics-related tasks. The findings contribute to the growing body of research examining the role of resource-efficient AI systems in education and provide insights into the trade-offs between computational efficiency and reasoning performance in the context of mathematics education.

SLMs are able to generate coherent answers, but may produce inaccurate information, which makes it necessary to critically evaluate their results. Even advanced models can produce false information, which is particularly problematic in problems that require multi-step reasoning, as just one logical error can derail a complex problem-solving process (Lightman et al. 2024). According to our results, Llama 3.2 3B had the lowest performance in solving mathematical problems, while it outperformed the other models in explaining the misconceptions behind incorrect answers. This indicates that models that produce accurate numerical answers do not necessarily produce diagnostically appropriate interpretations of incorrect answers. Consequently, the evaluation of models for formative assessment requires specialised measurement indicators, tailored to the tasks in question, which reflect not only mathematical correctness, but also the relevance, specificity and pedagogical suitability of the explanations generated. Deriving a mathematically correct answer, formulating a convincing explanation of a misconception, and providing feedback that improves understanding are different aspects of the learning process and require appropriate skills from both teachers and models. In order to explain misconceptions in math problems, a model should first understand the incorrect answer and identify reasoning flaws, which is a different application than solving math problems (Macina et al. 2023). There are the following three possible roles for successful problem-solving that teachers can take into account when using SLMs: teaching about problem-solving (use of heuristic methods and problem-solving steps), teaching for problem-solving (use of problems as application exercises), and teaching through problem-solving (as a teaching method) (Schroeder and Lester 1989).

Furthermore, educators should know the capabilities and the limitations of the models to judge whether they are suitable for carrying out a specific activity (Jacinto and Carreira 2023). A primary source of difficulty for students lies in the dual cognitive demands of word problems, which require them to decode the linguistic structure of a problem and, at the same time, to apply the appropriate mathematical operations. Effective problem solving with verbal problems depends to a large extent on reading comprehension skills (Liu et al. 2025a). For gaps in basic mathematics, it can generate targeted solved exercises to improve students’ learning. Models excel in various tasks based on problem-solving and specialised challenges, thus highlighting their potential in interactive learning environments (Hocky and White 2022). However, according to the results of our study, there is a need for teachers to apply SLMs carefully, i.e., to avoid misusing them, as they may lead to insincere answers (Smart et al. 2024). Overuse of models can increase the risk of students learning very little and teachers being unable to adapt their teaching to students’ needs (Rudolph et al. 2023).

Experienced educators are valuable resources for identifying and explaining reasoning errors and misconceptions. These instructors have the knowledge and experience to spot mistakes and provide personalised feedback to improve learning outcomes (Smart et al. 2024). According to the results of the thematic analysis that have emerged from the assessments of the experienced educators in our study, SLMs can be used in mathematics teaching when the explanations for incorrect answers are not general explanations, overgeneralisation, incorrect interpretation, conceptual confusion, misidentification and partially correct. Error patterns often provide clues to internal problem-solving processes, and investigating them can provide important information (see Figure 10). The Phi-4 Mini model used in our study showed the lowest performance in explaining misconceptions, which means that SLMs are not necessarily the best representatives for explaining incorrect answers. However, prompt feedback, i.e. at the time it happens, can be of great value compared to waiting for feedback. SLMs are able to make this process easier and perhaps better (Smart et al. 2024). In this way artificial intelligence can aid the teaching process while teachers keep their judgment and teaching skills (Kasneci et al. 2023).

## *RQ1: How accurately can SLMs generate answers to students’ mathematics questions?*

Regarding the first research question, the findings indicate that fine-tuned SLMs can achieve solid performance in solving mathematical problems. Our findings align with prior studies showing that domain-specific fine-tuning can substantially enhance the mathematical reasoning capabilities of smaller models (via Ensembles 2025; Liu et al. 2023).

Thus, the results suggest that SLMs can effectively support procedural and multi-step mathematical reasoning tasks despite operating under substantially lower computational requirements than larger models. This finding is particularly important for educational contexts where access to advanced computational infrastructure may be limited. From a practical perspective, SLMs could support students by providing immediate assistance, step-by-step explanations, and supplementary practice opportunities, while also supporting educators in content generation and tutoring-related activities.

At the same time, the findings highlight important limitations. Although the models achieved relatively high accuracy, incorrect or unreliable outputs were still observed, reinforcing concerns about the trustworthiness of AI-generated educational content (Zhou et al. 2026; Gregorcic and Pendrill 2023). In mathematics education, where problems often require precise and verifiable solutions, even occasional inaccuracies may negatively affect learning if students rely solely on model outputs and uncritically. Prior research suggests that students may struggle to identify incorrect AI-generated responses, particularly when explanations appear coherent or authoritative (Gregorcic and Pendrill 2023). Consequently, the educational value of language models depends not only on their ability to generate correct answers, but also on learners’ and educators’ capacity to critically evaluate these outputs, and the context in which those models were put into practice.

This challenge underscores the continued importance of teacher involvement and critical thinking in AI-supported learning environments. In the second stage of the study, mathematics educators were therefore included in the evaluation process to assess the pedagogical quality and correctness of the generated explanations. Such human oversight remains essential, as critical evaluation skills are necessary to distinguish reliable information from misleading or inaccurate model outputs (Lorencova et al.´ 2019). Rather than replacing teachers, the findings suggest that SLMs are better conceptualized as assistive tools that can augment instructional practices and support scalable formative feedback when integrated within pedagogically informed learning designs.

## *RQ2: To what extent can SLMs generate diagnostically appropriate explanations of mathematical misconceptions, as evaluated by mathematics educators?*

Regarding the second research question, the findings suggest that fine-tuned SLMs can generate pedagogically meaningful explanations of students’ misconceptions in mathematics, although performance varies across models and mathematical domains. Following fine-tuning on the EEDI dataset, 29 model-generated explanations were evaluated by thirty mathematics education experts through a blind assessment process. Our findings suggest that SLMs can generate plausible interpretations of incorrect answers, but their correctness remains inconsistent.

The illustrative cases highlight the importance of diagnostic specificity. Accepted explanations identified misunderstandings involving operation order, measurement units, and conditions governing mathematical relationships. Such interpretations could help teachers formulate follow-up questions or select contrasting examples to investigate learners’ difficulties. Furthermore, regarding the accepted explanations, in most cases, the models provided different justifications for the incorrect answers but still had the same correct explanation. However, the evaluation established educator-judged correctness rather than improvements in teachers’ understanding or instructional practice. Generated explanations should therefore be treated as diagnostic hypotheses requiring verification, consistent with approaches that position AI as complementary to teacher expertise (Jeon and Lee 2023).

For teacher-facing learning analytics, these findings emphasise the need to evaluate the interpretations communicated to educators. Research on conversational dashboards and explainable assessment demonstrates the potential of AI to make learning data more accessible and support evidence-based reasoning (Wang et al. 2025c; Wei et al. 2026). Our study complements this work by examining whether compact models produce explanations that educators judge to correctly identify mathematical misconceptions.

Nevertheless, occasional inaccuracies and inconsistencies were observed, which are likely associated with limitations in the reasoning capabilities of current SLM architectures (Han et al. 2024). Despite these limitations, educators reported that many of the generated explanations aligned closely with valid mathematical reasoning and pedagogically appropriate interpretations of students’ misconceptions. In particular, *Llama 3.2 3B Instruct* and *Qwen 2.5 7B Instruct* demonstrated the strongest alignment with expert judgments, matching the reference explanations in 21 and 16 cases, respectively. In 8, 13, and 24 cases, Llama 3.2 3B Instruct, Qwen 2.5 7B Instruct, and Phi-4 Mini Instruct, respectively, provided incorrect explanations. In most of these cases, the explanations they provided involved incorrectly understanding the incorrect answer, resulting in wrong explanations (see Figure 10). Furthermore, the results further revealed substantial variation across mathematical domains, including arithmetic, algebra, geometry, and statistics.

From an educational perspective, these findings highlight the potential of SLMs to function as scalable formative feedback tools capable of supporting conceptual understanding and misconception diagnosis. This enables educators to gain insight into what students know and how they think, and subsequently use this knowledge to make more effective instructional decisions that enhance student learning (Davis and McGowen 2007). Their relatively low computational requirements make them particularly suitable for deployment in low-resource or edge-device environments, such as smartphones and offline learning systems (Samal et al. 2025). Furthermore, their adaptability through parameter-efficient fine-tuning enables the development of domain-specific educational applications tailored to specialized learning contexts (Koutcheme et al. 2026).

At the same time, the findings also underscore important limitations. Although SLMs performed well in several tasks, their effectiveness declined in situations requiring deeper conceptual reasoning or more sophisticated explanatory capabilities. This variability suggests that SLM-generated feedback should be interpreted cautiously and supported by human oversight, particularly in high-stakes educational contexts. Consequently, rather than viewing SLMs as replacements for teachers or larger AI systems, the results support a complementary perspective in which SLMs, LLMs, and human educators each contribute distinct strengths within hybrid educational ecosystems (Chang et al. 2024). In such settings, SLMs may provide efficient and scalable feedback, while human teachers and larger models continue to play a critical role in supporting deeper conceptual understanding and pedagogical judgment. Our findings align with Chan and Tsi (2024), who argue that educators should seek to integrate these models effectively into their teaching practice, without regarding these tools as a substitute for their own role.

## Limitations and Future Works

Despite the contributions of this study, certain limitations should be taken into consideration. First, the evaluation was conducted using a relatively small sample of 29 randomly selected questions and three fine-tuned SLMs. Consequently, the findings may have been influenced by specific design choices, including the selection of models, datasets, prompting strategies, and fine-tuning procedures. Second, the human evaluation involved thirty experienced mathematics educators, which may limit the generalizability of the results and the robustness of the pedagogical assessment. Although these methodological decisions were carefully justified, particularly the use of widely adopted open-source SLMs and established benchmark datasets, future research should examine a broader range of models, datasets, and educational contexts.

Furthermore, our findings do not provide evidence regarding the long-term educational impact of SLM generated feedback on students’ conceptual understanding, engagement, or achievement. Future work could therefore incorporate classroom-based interventions, student-centered evaluations, and longitudinal designs to better assess the pedagogical effectiveness of SLM-supported learning environments.

Despite these limitations, the findings highlight the potential of SLMs as resource-efficient tools for providing scalable and timely support in mathematics education, particularly in low-resource or infrastructure-constrained settings. Future research should extend this work by evaluating additional SLM architectures, conducting large-scale comparative studies across diverse mathematical domains, and exploring hybrid human–AI instructional approaches. Further investigation into the pedagogical quality, reliability, and explainability of SLM-generated feedback will also be important for supporting the responsible integration of AI systems into educational practice.

## Conclusions

In this study, we investigated whether fine-tuned SLMs can effectively support mathematics education by generating answers to mathematical problems and explaining students’ misconceptions. To this end, we evaluated three instruction-tuned SLMs—*Llama 3.2 3B Instruct*, *Phi-4 Mini Instruct*, and *Qwen 2.5 7B Instruct*—fine-tuned on the GSM8K and EEDI datasets. The GSM8K dataset was used to assess mathematical problem-solving performance, whereas the EEDI dataset was used to evaluate the models’ ability to identify and explain students’ misconceptions.

When it comes to the first RQ, the findings indicate that SLMs can achieve strong performance in generating answers to students’ mathematical questions, particularly when fine-tuned on domain-specific datasets. Concerning the second RQ, the results suggest that SLMs could be considered as viable tools for supporting formative feedback in mathematics education. The findings demonstrate that SLMs can produce plausible diagnostic interpretations, while variation in educator acceptance highlights the need for teacher verification. Moreover, the results of the study contribute to teacher-facing learning analytics by examining the correctness of generated interpretations that could inform teachers’ understanding of learners’ difficulties. However, performance varied across mathematical domains and task complexity, with the models demonstrating better effectiveness in procedural tasks than in conceptually demanding explanations.

Overall, the findings highlight the potential of SLMs as resource-efficient and scalable AI tools for mathematics education, while also underscoring the importance of human oversight and pedagogically informed integration when deploying such systems in educational contexts.

## Acknowledgments

The authors would like to express their deepest gratitude to the participants of the research study for their assistance. This work is funded by the Research Council of Norway (RCN) through the AI Centre for the Empowerment of Human Learning (AI LEARN) with a project number 357493 and the European Union’s Horizon Europe research and innovation programme under the Marie Skłodowska-Curie grant agreement No 101210859.

## Author contributions

Eleni A. Dimitriadou & Michail Giannakos: Writing – review & editing – original draft. Both authors read and approved the final manuscript.

## Corresponding Author

Correspondence to Eleni A. Dimitriadou (eleni.a.dimitriadou@ntnu.no).

## Funding

This work is funded by the Research Council of Norway (RCN) through the AI Centre for the Empowerment of Human Learning (AI LEARN) with a project number 357493 and the European Union’s Horizon Europe research and innovation programme under the Marie Skłodowska-Curie grant agreement No 101210859.

## Data availability

Data will be made available on request.

# Declarations

## Ethics approval and consent to participate

The study was approved by the Norwegian Agency for Shared Services in Education and Research (SIKT) (Reference number 782234), ensuring compliance with established ethical standards. The study was conducted in accordance with the principles of the Declaration of Helsinki and all applicable national guidelines and regulations for research involving human participants and it followed the Norwegian Guidelines for Research Ethics in the Social Sciences and Humanities (NESH) (guidelines-for-research-ethics-in-the-social-sciences-and-the-humanities.pdf) which explicitly cover educational research. Written informed consent was obtained from all participants prior to their participation in the study. Participants were assured that their data would be treated confidentially and were informed of their right to withdraw from the study at any time without providing a reason.

## Consent for publication

Not applicable. The manuscript contains no identifiable personal information, images or videos of individual participants.

## Declaration of originality

The authors declares that this manuscript is original work. It has not been published previously, either in whole or in part, and is not under consideration for publication elsewhere.

## Competing interests

The authors declare no competing interests.

# Appendix

**Table 6.** Results of the logistic mixed model, with explanation acceptance/rejection as the outcome, explanation source and item as the predictors, and educator as intercept. * $p < .05$, ** $p < .01$, and *** $p < .001$.

| Variable | Estimate (95% CI) | p-value |
| --- | --- | --- |
| Reference (Qwen, Question 1) | 3.34 (2.01, 5.55) | **<.001***** |
| Llama 3.2 3B Instruct | 1.67 (1.36, 2.04) | **<.001***** |
| Phi 4 mini Instruct | 0.33 (0.27, 0.41) | **<.001***** |
| Question 2 | 0.38 (0.20, 0.73) | **0.004**** |
| Question 3 | 0.52 (0.27, 0.99) | **0.048*** |
| Question 4 | 0.30 (0.15, 0.57) | **<.001***** |
| Question 5 | 0.75 (0.38, 1.46) | 0.395 |
| Question 6 | 1.00 (0.51, 1.97) | 1.000 |
| Question 7 | 0.54 (0.28, 1.05) | 0.068 |
| Question 8 | 0.24 (0.13, 0.46) | **<.001***** |
| Question 9 | 0.89 (0.45, 1.74) | 0.730 |
| Question 10 | 0.64 (0.33, 1.23) | 0.180 |
| Question 11 | 0.57 (0.30, 1.10) | 0.096 |
| Question 12 | 0.15 (0.08, 0.29) | **<.001***** |
| Question 13 | 0.20 (0.10, 0.38) | **<.001***** |
| Question 14 | 0.33 (0.17, 0.63) | **<.001***** |
| Question 15 | 0.10 (0.05, 0.21) | **<.001***** |
| Question 16 | 0.20 (0.10, 0.38) | **<.001***** |
| Question 17 | 0.23 (0.12, 0.44) | **<.001***** |
| Question 18 | 0.08 (0.04, 0.16) | **<.001***** |
| Question 19 | 0.64 (0.33, 1.23) | 0.180 |
| Question 20 | 0.60 (0.31, 1.17) | 0.133 |
| Question 21 | 0.40 (0.21, 0.77) | **0.006**** |
| Question 22 | 0.57 (0.30, 1.10) | 0.096 |
| Question 23 | 0.79 (0.41, 1.55) | 0.495 |
| Question 24 | 0.33 (0.17, 0.63) | **<.001***** |
| Question 25 | 0.18 (0.09, 0.34) | **<.001***** |
| Question 26 | 0.16 (0.08, 0.31) | **<.001***** |
| Question 27 | 0.27 (0.14, 0.51) | **<.001***** |
| Question 28 | 0.23 (0.12, 0.44) | **<.001***** |
| Question 29 | 0.22 (0.11, 0.42) | **<.001***** |